\documentclass{article} \usepackage{iclr2027_conference,times}

\usepackage{amsmath,amsfonts,bm}

\def\eqref#1{equation~\ref{#1}}

\def\1{\bm{1}}

\DeclareMathAlphabet{\mathsfit}{\encodingdefault}{\sfdefault}{m}{sl}
\SetMathAlphabet{\mathsfit}{bold}{\encodingdefault}{\sfdefault}{bx}{n}

\usepackage{float}
\usepackage{hyperref}
\usepackage{url}
\usepackage{booktabs}
\usepackage{graphicx}
\usepackage{placeins}
\usepackage{amsmath,amssymb,amsthm}
\usepackage[T1]{fontenc}
\usepackage{enumitem}\setlist{nosep}

\iclrfinalcopy

\title{The Dimensional Cost of Context in Language Models}

\author{Alexandre Quemy \\
Hother Labs \\
Centre for Credible AI, Warsaw University of Technology \\
\texttt{alexandre@hother.io}}

\newtheorem{theorem}{Theorem}

\newtheorem{proposition}[theorem]{Proposition}

\begin{document}

\maketitle

\begin{abstract}
Low-dimensional structure in language-model alone does not determine how much of a language model's width is needed to preserve its predictions. Nor does failure of a narrow reconstruction establish that more directions are needed. We measure the smallest rank of a shared linear map that preserves next-token distributions within a fixed KL tolerance, which we call the context requirement dimension. Across 21 models from nine families, our fitted maps need 58--80\% of the final-state width to preserve predictions across prefixes, even though sensitivity at each prefix concentrates in only a few directions. These sensitive directions change from one prefix to another while intermediate layers generally require less width. Smaller subspaces can nevertheless contain accurate reconstructions that shared maps fail to recover. We also use a low-rank prediction to identify likely next tokens, then refine their probabilities using the original state. A rough prediction can guide an adaptive readout that preserves predictions more accurately than a fixed readout using the same number of scalar projections. This correction also reduces the shift towards frequent tokens during generation. These results support improving how directions are selected and used before increasing the rank of a shared map.
\end{abstract}

\section{Introduction}

Several measurements make language-model states appear low-dimensional. For instance, activation variance can concentrate in a few directions \citep{timkey2021bark,sun2024massive,salfati2026variance}. Estimates of intrinsic dimension can also be much smaller than the residual width \citep{valeriani2023geometry,cheng2023bridging}, and around a single prediction, the output Fisher metric may have low effective rank \citep{park2026softmax,wang2026fishback}. One may think that reducing residual width could lower computational cost, but the retained space must preserve predictions across prefixes \citep{ashkboos2024slicegpt,sakr2024espace}.

On the other hand, preserving most activation variance does not guarantee preserving next-token predictions \citep{salfati2026variance,quemy2026function}. Measuring sensitivity around one prediction helps identify the directions that matter, but does not show whether the same directions work across prefixes. One prediction may depend on a small set of directions and another on a different set. Each prediction can therefore appear low-dimensional while preserving predictions across a corpus may require much of the residual width. Corpus-level Jacobian analyses already find broad geometry across inputs \citep{sarkar2026causal,gurnee2026verbalizable}. What remains unclear is how much of this space a fixed reconstruction must retain, and whether a rough prediction can identify a smaller set of directions sufficient for the current prefix.

At a fixed measurement budget, selecting directions for each prefix may preserve predictions better than retaining more shared directions. A failed reconstruction may therefore reflect the use of one fixed set of directions, rather than a need for more dimensions.

In this paper, we study how many directions a reconstruction shared across prefixes must retain, both inside the network and at the final residual state, to preserve the model's next-token distributions. We also ask why this requirement can be much larger than the dimension measured around one prediction.

We answer these questions by fitting a rank-$k$ reconstruction at a chosen depth, leaving all model weights unchanged. We evaluate the same map on unseen prefixes using KL between the intact and reconstructed output distributions. For a given fitting procedure, we call the smallest tested rank meeting the mean-KL tolerance the \emph{context requirement dimension}. We then test whether choosing additional measurements from a rough prediction preserves the output distribution with fewer measurements than a fixed map.

Our contributions are:
\begin{itemize}[leftmargin=*,nosep]
  \item Across 21 models from nine families, our fitted maps first meet the tolerance at $58.3$--$80\%$ of model width. Inside the network, the requirement is usually lower, most clearly in the first half of the depth, and remains substantial.
  \item We show that selecting additional directions for the current prefix is more effective than retaining more fixed directions. A shared low-rank map identifies likely next tokens, then a correction recovers their relative probabilities from the original state. Training the map to minimise KL after this correction meets the tolerance with $23$--$25\%$ fewer state measurements than fitted fixed maps.
  \item A median of $1.5\%$ of model width captures $90\%$ of the Fisher sensitivity around one prediction. These sensitive directions vary between prefixes, even when the observed next token is unchanged. We prove that Fisher sensitivity can concentrate around one direction at each prefix while its average spreads across nearly all directions.
  \item We show that output-Fisher-weighted PCA reconstruction of final states shifts generation towards frequent tokens. At half width, the median share outside the 1,000 most frequent token types falls by $9.3$ percentage points. Correcting the relative probabilities of likely next tokens substantially reduces this shift compared with fixed maps using the same total number of directions.
\end{itemize}

The rest of the paper is organized as follows. Section 2 reviews related work, Section 3 measures shared width at the output and across depth, Section 4 studies prefix-specific sensitivity and corrections, and Section 5 evaluates generation. We discuss implications and limitations in Section 6.

\section{Related Work}

\paragraph{Local and shared dimensions.}

Low dimension can refer to different objects. Intrinsic-dimension estimates describe activation geometry and how it changes across layers \citep{valeriani2023geometry,cheng2023bridging,cheng2025abstraction,schulte2026rethinking}. The linear representation hypothesis concerns directions representing individual concepts \citep{park2024linear}. It does not imply that one low-rank subspace preserves the model's complete predictions across prefixes. Output-aware methods instead measure which directions affect one prediction through the unembedding or local softmax Fisher metric \citep{park2026softmax,wang2026fishback}. \citet{sarkar2026causal} measure the effective rank of an expected Jacobian outer product across inputs. \citet{gurnee2026verbalizable} construct a representation space from Jacobians averaged across prompts and conclude that few of its directions are active at one position, although the full space spans much of the residual stream at later layers.
These findings connect local sensitivity to the broader space used across inputs. We measure the rank required by one shared reconstruction to preserve full output distributions on unseen prefixes, both inside the network and at the output.

\paragraph{Fixed-subspace compression.}
Activation variance need not match predictive importance \citep{timkey2021bark,salfati2026variance,shihab2026beyond}, so reconstructing activation geometry can fail to preserve next-token predictions \citep{quemy2026function}. Existing width-reduction methods can compensate through learned rotations, calibration, or retraining \citep{ashkboos2024slicegpt,sakr2024espace}. In this paper, instead, we keep the model fixed, insert one shared reconstruction at a chosen depth, and measure its effect on the output distribution after the remaining blocks have run.

\paragraph{Token frequency under compression.}
Compression may also affect some outputs more than others. Previous work finds larger errors on infrequent examples \citep{hooker2019compressed,ahia2021lowresource}. Language models can encode token frequency in an output bias or in the final state, while other directions counter this preference when the prefix supports another token \citep{meister2023natural,macocco2025nuisance,liu2026geometry}. We leverage these findings and test whether low-rank reconstruction similarly shifts generation towards frequent tokens.

\section{Width Required Across Prefixes}\label{sec:dimensional-cost}

In this section, we measure how many directions a reconstruction shared across prefixes must retain to preserve next-token predictions. We first apply the reconstruction to the final output state, then repeat the measurement at intermediate layers.

\subsection{Measurement}\label{sec:measurement}

Let $c=(w_1,\ldots,w_t)$ denote the token prefix used to predict $w_{t+1}$. Let $h(c)\in\mathbb R^D$ be the final state after normalization, immediately before the output head, where $D$ is the model width. We replace this state with $R_k(h(c))$, while keeping the model and output head fixed. For a given rank $k$, the reconstruction is
\[
R_k(h)
=\mu+A_k(h-\mu),
\qquad
\operatorname{rank}(A_k)\leq k,
\]
where $\mu$ is the mean final state on the fitting data. The reconstruction preserves the fitting mean $\mu$ and retains at most $k$ directions of variation around it. Let $W_U$ be the unembedding matrix, and $b\in\mathbb R^{|\mathcal V|}$ the output bias. The reconstructed prediction is
\[
p_k(\cdot\mid c)
=\operatorname{softmax}\!\left(W_UR_k(h(c))+b\right).
\]

Let $p_\theta(\cdot\mid c)$ be the intact model prediction. We compare it with $p_k(\cdot\mid c)$ using Kullback-Leibler (KL) divergence, $\Delta_k(c)=D_{\mathrm{KL}}(p_\theta(\cdot\mid c)\|p_k(\cdot\mid c))$.
Let $\mathcal K\subseteq\{0,\ldots,D\}$ be the set of evaluated ranks. For a set of prefixes $\mathcal C$, the \emph{context requirement dimension} is the smallest rank in $\mathcal K$ whose average distortion is below a tolerance $\tau$:
\[
k_\tau(\mathcal C)
=\min\left\{
k\in\mathcal K:
\frac{1}{|\mathcal C|}\sum_{c\in\mathcal C}\Delta_k(c)
\leq\tau
\right\}.
\]
We use $\tau=\log(1.05)=0.0488$ nats. This corresponds to a $5\%$ increase in perplexity when next tokens are distributed according to the intact model. 

For each rank $k$, the same reconstruction $R_k$ is applied to every prefix in $\mathcal C$. Thus, $k_\tau(\mathcal C)$ measures the rank required by one shared reconstruction, not by a separate subspace for each prediction. This tests whether the final states admit a common low-dimensional representation. 

A high measured rank could reflect how the map is fitted rather than how many directions are needed. We therefore compare four ways of constructing $A_k$: PCA, output-Fisher-weighted PCA, paired-Fisher training, and KL training. All four methods are evaluated with the same KL distortion $\Delta_k(c)$ defined above. The Fisher-based methods estimate how strongly a state error changes the next-token distribution.

\begin{itemize}[leftmargin=*,nosep]
  \item \textbf{PCA} retains the directions with the largest activation variance. It uses $A_k=V_kV_k^\top$, where the columns of $V_k$ are the $k$ principal directions of the centred states. It does not use the output head or the model's predictions.
  \item \textbf{Output-Fisher-weighted PCA} weights reconstruction errors by their estimated effect on the output distribution before applying PCA. It uses $A_k=S^{-1}U_kU_k^\top S$, where $S$ is the square root of the regularised corpus-average Fisher matrix and the columns of $U_k$ are the principal directions of $S(h-\mu)$.
  \item \textbf{Paired-Fisher training} learns the reconstruction using a quadratic approximation to KL, with a separate Fisher matrix for each prefix. It uses $A_k=UV^\top$, with $U,V\in\mathbb R^{D\times k}$.
  \item \textbf{KL training} learns the reconstruction by directly minimising KL between the intact and reconstructed predictions. It also uses $A_k=UV^\top$, with learned matrices $U,V\in\mathbb R^{D\times k}$.
\end{itemize}

We use KL training for the main measurement because it minimises the distortion used to define $k_\tau(\mathcal C)$. PCA tests whether variance is a good proxy for predictive importance.

The Fisher-based methods use the softmax geometry studied by \citet{park2026softmax}. Output-Fisher-weighted PCA adapts metric-weighted low-rank approximation to residual states \citep{hsu2022weighted}. Appendix~\ref{app:fisher-pca} defines all four methods and gives the fitting procedure.

\subsection{Final-State Requirement}\label{sec:empirical-shared-rank}

We test 21 models from nine families on WikiText-103. We fit the reconstructions on 300 articles, select trained maps using 75 validation articles, and evaluate them on 75 separate test articles. We report rank as a fraction of model width, $k/D$. Appendix~\ref{app:reproducibility} describes how we prepare the data and how we fit the maps.

\begin{figure*}[t]
  \centering
  \includegraphics[width=0.94\textwidth]{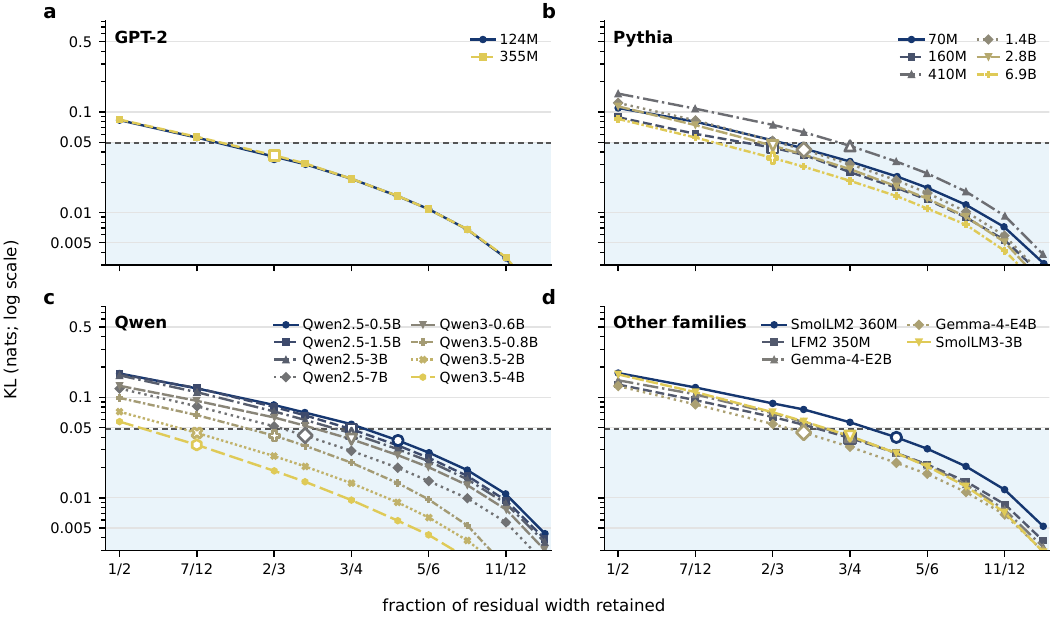}
  \caption{Mean KL on unseen WikiText-103 prefixes as retained width increases. Each curve represents one model. Hollow markers mark its first passing rank. The shaded region marks the KL tolerance.}
  \label{fig:requirement-scale}
\end{figure*}

Figure~\ref{fig:requirement-scale} shows first passing ranks between $58.3\%$ and $80\%$ of model width, with a median of $70\%$. Repeating the measurement on three disjoint article pools leaves the first passing rank unchanged for GPT-2, Pythia-410M and Qwen2.5-0.5B. Appendix~\ref{app:additional-results} reports the selected fits and additional controls.
\FloatBarrier

Table~\ref{tab:method-comparison} compares the four fitting methods. The two trained methods first pass at the same rank in every model, at or below both untrained maps. Ordinary PCA usually requires more width, indicating that preserving variance is not the same as preserving predictive power. More importantly, larger models do not consistently pass at smaller fractions of their width.

\begin{table*}[t]
\centering
\caption{Smallest retained-width fraction meeting the KL tolerance. Both trained methods use up to 4,900 updates with validation-selected learning rate.}
\label{tab:method-comparison}
\footnotesize
\setlength{\tabcolsep}{4pt}
\begin{tabular}[t]{@{}lcccc@{}}
\toprule
Model & PCA & \shortstack{Fisher\\PCA} & \shortstack{Paired\\Fisher} & \shortstack{KL\\training} \\
\midrule
GPT-2 & .80 & .75 & $2/3$ & $2/3$ \\
GPT-2 Medium & .80 & .75 & $2/3$ & $2/3$ \\
\midrule
Pythia-70M & $5/6$ & $23/24$ & .70 & .70 \\
Pythia-160M & .80 & .75 & $2/3$ & $2/3$ \\
Pythia-410M & $7/8$ & .80 & .75 & .75 \\
Pythia-1.4B & $5/6$ & .75 & .70 & .70 \\
Pythia-2.8B & .80 & .75 & $2/3$ & $2/3$ \\
Pythia-6.9B & .75 & .70 & $2/3$ & $2/3$ \\
\midrule
SmolLM2-360M & $7/8$ & ${5/6}$ & .80 & .80 \\
SmolLM3-3B & $7/8$ & .80 & .75 & .75 \\
LFM2-350M & $5/6$ & .80 & .75 & .75 \\
\bottomrule
\end{tabular}
\hfill
\begin{tabular}[t]{@{}lcccc@{}}
\toprule
Model & PCA & \shortstack{Fisher\\PCA} & \shortstack{Paired\\Fisher} & \shortstack{KL\\training} \\
\midrule
Qwen2.5-0.5B & $7/8$ & ${5/6}$ & .80 & .80 \\
Qwen2.5-1.5B & $7/8$ & .80 & .75 & .75 \\
Qwen2.5-3B & $7/8$ & .80 & .75 & .75 \\
Qwen2.5-7B & .80 & .75 & .70 & .70 \\
Qwen3-0.6B & $5/6$ & .80 & .75 & .75 \\
Qwen3.5-0.8B & .80 & .75 & $2/3$ & $2/3$ \\
Qwen3.5-2B & .75 & ${2/3}$ & $7/12$ & $7/12$ \\
Qwen3.5-4B & .70 & ${2/3}$ & $7/12$ & $7/12$ \\
\midrule
Gemma-4-E2B & .80 & $5/6$ & .75 & .75 \\
Gemma-4-E4B & .80 & .80 & .70 & .70 \\
\bottomrule
\end{tabular}
\end{table*}

Not that these are the best maps found by our fitting procedures, not lower bounds. Appendix~\ref{app:additional-results} reports controls across article samples, training stages and text distributions.

\subsection{Requirement Across Depth}\label{sec:depth-requirement}

At the output, any information lost through reconstruction directly affects the prediction. Earlier in the network, the remaining blocks can still change the reconstructed state. We test whether this allows lower-rank reconstructions to preserve the final prediction.
We repeat the measurement at one-quarter, one-half and three-quarters of the network depth, inserting one map at a time. At each depth, one shared reconstruction is fitted at the input of a block. At the chosen layer, we leave a state unchanged if its norm exceeds five times the median state norm in the same input sequence. The remaining blocks and the output head then run unchanged, and we measure KL on the same unseen articles. Causal dimensionality remains approximately constant across the layers tested by \citet{sarkar2026causal}, whereas the Jacobian-defined J-space broadens towards the output \citep{gurnee2026verbalizable}. Neither quantity is the finite-KL reconstruction rank measured here.

\begin{figure*}[t]
  \centering
  \includegraphics[width=\textwidth]{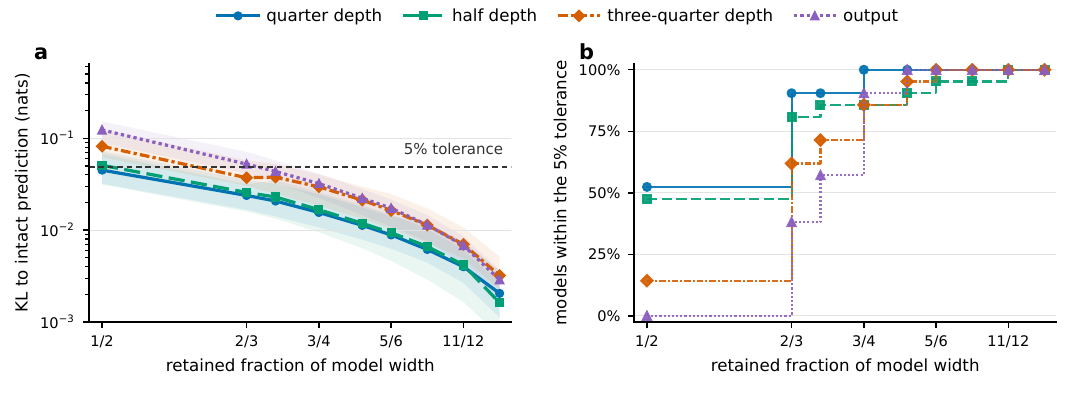}
  \caption{Requirement across depth. \textbf{(a)} Median KL and interquartile range across 21 models. \textbf{(b)} Fraction of models within tolerance. The depth and output fitting procedures are specified in Appendix~\ref{app:reproducibility}.}
  \label{fig:depth-frontier}
\end{figure*}

Figure~\ref{fig:depth-frontier} shows the KL across retained widths and the share of models that pass the tolerance for the depth experiment. At the same width, reconstructing an intermediate state usually changes the final prediction less than reconstructing the output state. At two-thirds width, 13 of the 21 models pass at three-quarter depth, against 8 at the output. The advantage is small at larger widths: every model passes by five-sixths at three-quarter depth and by four-fifths at the output. However, the profile is not monotonic: an additional one-eighth-depth measurement gives higher half-width KL than one-quarter depth in 8 of 10 models (Appendix~\ref{app:additional-results}). Remaining blocks may compensate for some early errors, but this experiment does not isolate such recovery from differences between the states themselves.

The rank required at the output should therefore not be treated as the minimum width needed to preserve predictions inside the network.

\section{Prefix-Specific Sensitivity}\label{sec:local-global}

Section~\ref{sec:dimensional-cost} found that our shared linear reconstructions retain much of the model width to preserve predictions. Previous work finds that, for one prefix, the output Fisher metric is often concentrated in a few residual-stream directions \citep{park2026softmax,wang2026fishback}. These two findings are compatible if the sensitive directions change between prefixes. This section studies whether different prefixes rely on different sensitive directions, even when their observed next token is the same.

\subsection{Local and Shared Sensitivity}

Does low-dimensional sensitivity at each prefix imply that the same low-dimensional subspace works across prefixes? Not necessarily. Each prefix can be sensitive to few directions without those directions being shared across prefixes.

For prefix $c_i$, let $p_i=p_\theta(\cdot\mid c_i)$ be the intact next-token distribution. Its local output Fisher metric is
\[
G(c_i)=W_U^\top[\operatorname{diag}(p_i)-p_ip_i^\top]W_U,
\]
which we abbreviate as $G_i=G(c_i)$. A direction has a large value under metric $G_i$ when a small change along that direction strongly affects the output distribution. For positive weights $\pi_i$ summing to one, the corpus-average metric is $\overline G=\sum_i\pi_iG_i$.
If the dominant directions are similar across prefixes, $\overline G$ remains concentrated. If they differ, $\overline G$ can be broad even when every $G_i$ is concentrated.
We measure this concentration by the participation rank, defined for a positive semidefinite matrix $M$ as
\[
\operatorname{PR}(M)=\frac{\operatorname{tr}(M)^2}{\operatorname{tr}(M^2)}.
\]

\begin{proposition}[Local-to-global Fisher separation]\label{prop:local-global-fisher}
For every width $D\geq1$ and every $\eta>0$, there is a biasless, full-support softmax model with $D$ prefixes such that every local Fisher matrix has exact rank $D$ while
\[
\operatorname{PR}(G_i)<1+\eta\quad\text{for every }i,
\qquad
\operatorname{PR}\!\left(\frac1D\sum_{i=1}^D G_i\right)>D-\eta.
\]
\end{proposition}

The proof is provided in Appendix~\ref{app:formal-local-global}.
The proposition gives an exact example of the local-to-global broadening studied empirically through expected Jacobian rank \citep{sarkar2026causal}.
The proposition shows that sensitivity can concentrate along one direction at each prefix while the average spreads across all $D$ directions. The construction does not depend on the observed next-token labels, which may all be identical. The proposition does not determine how many directions must be retained to stay within our KL tolerance. We next test whether sensitive directions vary in trained models and whether this variation matters for reconstruction.

\subsection{Trained Models}\label{sec:trained-models}

We test two aspects of the local prefix sensitivity. First, we measure how many directions capture the global sensitivity as more prefixes are combined. Second, we test whether the state component removed by $R_k$ has a larger effect under the Fisher metric of its own prefix or, instead, is equally important for another prefix with similar entropy and target-token frequency.

\paragraph{Accumulation across prefixes.}

We want to distinguish two reasons why sensitivity spreads across many directions: different prefixes may lead to different next tokens, or prefixes followed by the same token may still rely on different directions. We therefore compare the Fisher sensitivity of one prefix with the average over prefixes followed by the same observed token.

For the experiments, we report how many directions capture $90\%$ of the average Fisher sensitivity. Unlike participation rank, this gives a direct count of directions. For a set of prefixes $\mathcal C$, the average Fisher matrix is
$\overline G_{\mathcal C}
=
\frac{1}{|\mathcal C|}
\sum_{c\in\mathcal C}G(c)$.
Let
$
\lambda_1(\overline G_{\mathcal C})\geq\cdots\geq\lambda_D(\overline G_{\mathcal C})
$
be its eigenvalues. We define
\[
r_{90}(\mathcal C)
=
\min\left\{
k:
\frac{\sum_{j=1}^{k}\lambda_j(\overline G_{\mathcal C})}
{\operatorname{tr}(\overline G_{\mathcal C})}
\geq 0.9
\right\}.
\]
Thus, $r_{90}(\mathcal C)$ is the number of directions containing $90\%$ of the output sensitivity across the prefixes in $\mathcal C$. This measures Fisher sensitivity, not the rank needed to meet the KL tolerance in Section~\ref{sec:dimensional-cost}.

\begin{figure*}[t]
  \centering
  \includegraphics[width=0.80\textwidth]{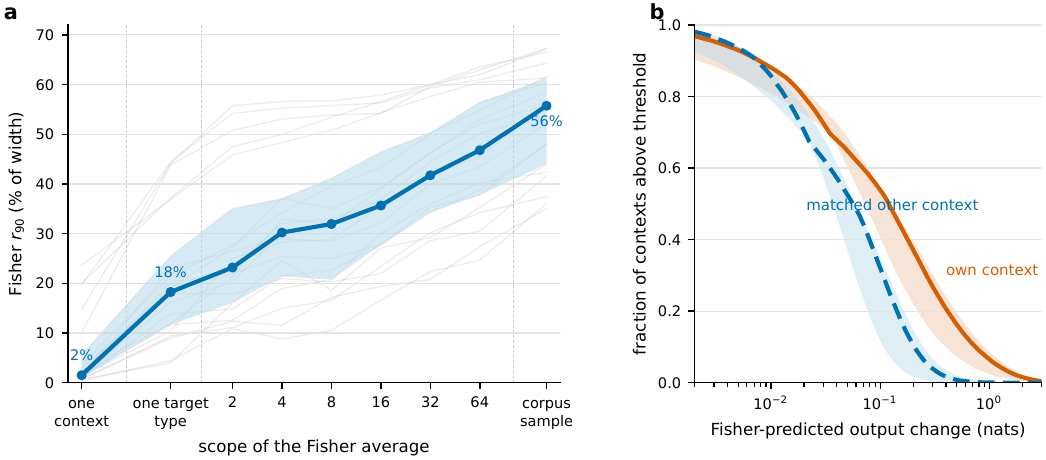}
  \caption{Prefix-specific output sensitivity. \textbf{(a)} The number of directions needed to capture $90\%$ of output sensitivity increases from one prefix to the corpus sample. \textbf{(b)} A state component removed for one prefix has a larger estimated effect under that prefix's Fisher metric than under the metric of a matched prefix.}
  \label{fig:local-global}
\end{figure*}

We measure $r_{90}(\mathcal C)$ in 21 models, starting with individual prefixes. We then group prefixes followed by the same vocabulary token, using 64--256 prefixes depending on the model. Groups use the observed next token in the dataset, not the model's prediction. This tests whether sensitive directions vary even when the observed next token is unchanged. We also vary the number of distinct next-token types from 1 to 64, sampling equally many prefixes per type while keeping the total number of prefixes fixed. For each group, we average its Fisher matrices and measure $r_{90}$. The results are reported in Figure~\ref{fig:local-global} and Appendix~\ref{app:local-subspace} gives the sampling details.

\FloatBarrier

Across all models, the median $r_{90}$ rises from $1.5\%$ of model width for one prefix to $18\%$ for prefixes followed by the same token, and to $55.7\%$ for the corpus sample. For one prefix, the local Fisher participation rank ranges from 4 to 13 across models. Sensitive directions therefore vary even between occurrences of the same next token.

We also compare the subspaces formed by the eight leading Fisher directions. Their mean overlap score is $0.34$ for prefixes followed by the same token and $0.12$ for different tokens in the same frequency class, where 1 means identical subspaces. Appendix~\ref{app:robustness} reports these overlap and grouping controls.

Therefore, token identity affects the sensitive directions but does not determine them.

\paragraph{Prefix-specific reconstruction errors.}

Different sensitive directions do not by themselves explain why a shared reconstruction would fails. We test whether the state component it removes is especially important for its own prefix. We use output-Fisher-weighted PCA at rank $D/2$. For each prefix $c$, the removed vector and its estimated effect on the prediction are
\[
e(c)=h(c)-R_{D/2}(h(c)),
\qquad
\widetilde\Delta(c)=\frac{1}{2}e(c)^\top G(c)e(c).
\]

At each held-out position, we keep the removed vector fixed and replace its prefix's Fisher matrix with one from a randomly selected prefix of similar entropy and target-token frequency. If prefix-specific sensitivity did not explain the effect of reconstruction, this replacement would have little effect. Appendix~\ref{app:prefix-specific-errors} gives the full protocol.

Figure~\ref{fig:local-global}b reports the results for all test positions, with the three matched reassignments averaged for each position. Using another prefix's Fisher matrix lowers the mean estimated KL by $69$--$70\%$ across GPT-2, Pythia-410M, and Qwen2.5-0.5B. The same removed vector therefore has a larger estimated effect under its own prefix's sensitivity. Prefixes with larger Fisher estimates also tend to have larger measured KL, with Spearman correlations of $0.94$--$0.998$.

The shared reconstruction therefore removes directions that matter specifically to the prefix being processed. This does not establish a minimum reconstruction rank though. It is consistent with the high requirement of Section~\ref{sec:dimensional-cost}: a shared map that discards a direction harms the prefixes that depend on it. Model-level values and controls are reported in Appendix~\ref{app:robustness}.

In conclusion, individual predictions have concentrated local sensitivity, but the sensitive directions vary between prefixes. This variation occurs within one target-token type and determines which reconstruction errors damage the output. A shared reconstruction must preserve predictions under many different local Fisher geometries. 

\subsection{Shared Maps with Prefix-Specific Corrections}\label{sec:reconstruction-errors}\label{sec:candidate-refinement}

The previous experiments show that sensitive directions depend on the prefix. A fixed map must retain information needed across many different prefixes. We ask whether a lower-rank shared map, followed by a prefix-specific correction, can preserve predictions with fewer state measurements overall. The practical choice is whether to widen the fixed map or spend the same measurement budget on directions selected for the current prediction.

The shared reconstruction $R_k$ first produces a rough next-token distribution. We select its $m$ most likely tokens, called the candidates, and compute their exact logits from the original state. These logits determine how we divide probability among the candidates. Their combined probability and every other token's probability remain unchanged. The refined prediction is
\[
p_{\mathrm{refined}}(\cdot\mid c)
=
\operatorname{softmax}\!\left(
\underbrace{W_U R_k(h(c))+b}_{\text{shared low-rank logits}}
+
\underbrace{\delta(h(c))}_{\text{prefix-specific correction}}
\right),
\]
where $\delta$ is zero outside the candidate set.

The correction restores the candidates' relative probabilities from the original state. We therefore train the shared map to minimise KL after correction, rather than also asking it to reproduce those probabilities on its own. The correction has no trainable parameters. We use the same fitting data and budget for two-stage and fixed-map comparisons, selecting the rank and candidate count on validation data. Appendix~\ref{app:candidate-method} gives the construction and training objective.

\begin{figure*}[t]
\centering
\includegraphics[width=\textwidth]{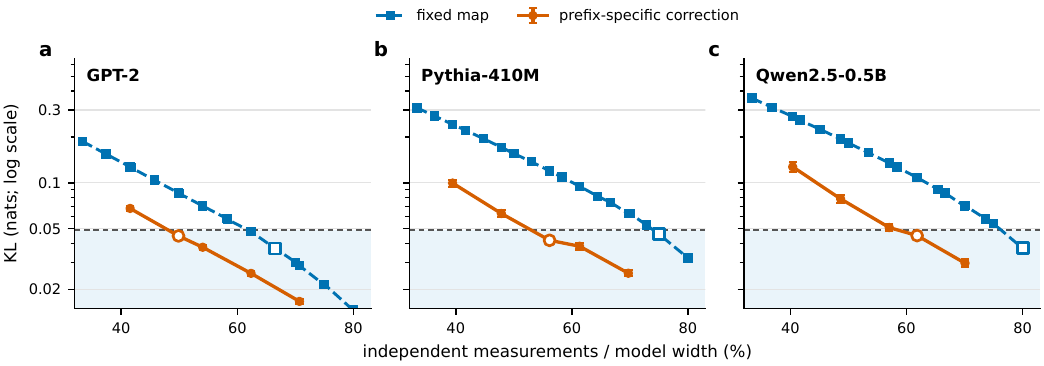}
\caption{KL versus the number of independent measurements. The two-stage reconstruction includes the extra token comparisons. Hollow markers show configurations selected to pass on validation; error bars give document intervals for the two-stage reconstruction.}
\label{fig:candidate-refinement}
\end{figure*}

The correction could help simply because it reads more of the state. Figure~\ref{fig:candidate-refinement} therefore compares it with fixed maps at the same total measurement count, including the correction. The two-stage reconstruction meets the tolerance with 383 measurements for GPT-2, 575 for Pythia-410M and 554 for Qwen2.5-0.5B, corresponding to $50\%$, $56\%$ and $62\%$ of model width. This is $23$--$25\%$ fewer measurements than the validation-selected fixed maps. Fixed maps with the same measurement counts remain above tolerance. Appendix Table~\ref{tab:adaptive-comparison} gives the configurations and uncertainty intervals.

To understand why the prefix-specific correction helps, we examine where the shared map makes errors. Starting from half-width KL-trained maps, we correct the relative probabilities among the intact model's most likely tokens. Their total probability and all other token probabilities remain unchanged. This removes $51$--$72\%$ of the KL across the three models (Appendix~\ref{app:candidate-analysis}). Much of the prediction error therefore comes from how the map distinguishes between plausible next tokens.

The two-stage method recovers these distinctions using candidates selected by its own rough prediction. It preserves predictions with fewer measurements than the fitted fixed maps. Training the shared map for the corrected prediction improves accuracy further, even when the rough prediction becomes less accurate. The shared map can therefore leave some token comparisons to the correction, while still identifying the candidates and predicting their combined probability and the probabilities of other tokens.

An open question is whether a smaller output head can match this accuracy by learning the correction from the reduced state and candidate identities alone.

\section{Low-Rank Reconstruction During Generation}\label{sec:generation}

Sections~\ref{sec:dimensional-cost} and~\ref{sec:local-global} evaluated next-token predictions on held-out prefixes. During generation, each sampled token becomes part of the next prefix, so each prediction affects those that follow. We ask whether applying the shared low-rank reconstruction to the final output state changes which tokens the model generates. Language models can encode token frequency in an output bias or in the final state. Other directions adjust predictions to the current prefix \citep{meister2023natural,liu2026geometry,macocco2025nuisance}. We hypothesise that removing some of these directions weakens this adjustment, increasing the share of frequent tokens. We also test whether the prefix-specific correction reduces this shift.

\subsection{Protocol}

For all 21 models, we generate 128 tokens from each of 200 held-out WikiText-103 prefixes. We use the output-Fisher-weighted PCA basis from Section~\ref{sec:dimensional-cost} to construct reconstructions at five ranks. At each rank, the same reconstruction is applied at every decoding step. Appendix~\ref{app:generation} gives the sampling settings and seeds.

We rank token types by their frequency in WikiText-103 validation text. We then measure the share of generated tokens inside the top 100 and outside the top 1,000. Changes in confidence or the overall size of the output error might also shift token frequencies. We test these explanations with temperature and noise controls. The temperature control adjusts the intact model's temperature to match the reconstruction's average output entropy, a measure of uncertainty. The noise control adds random noise with equal variance in every final-state direction, adjusting its scale to match the reconstruction's average KL from the intact model. Both controls are calibrated on held-out text before generation, and their settings remain fixed during generation. Appendix~\ref{app:generation} provides the full protocol. For GPT-2, Pythia-410M and Qwen2.5-0.5B, we also test the validation-selected two-stage configurations from Section~\ref{sec:candidate-refinement} against fixed maps with the same measurement count.

\subsection{Frequency Shift}

\begin{figure*}[t]
  \centering
  \includegraphics[width=0.80\textwidth]{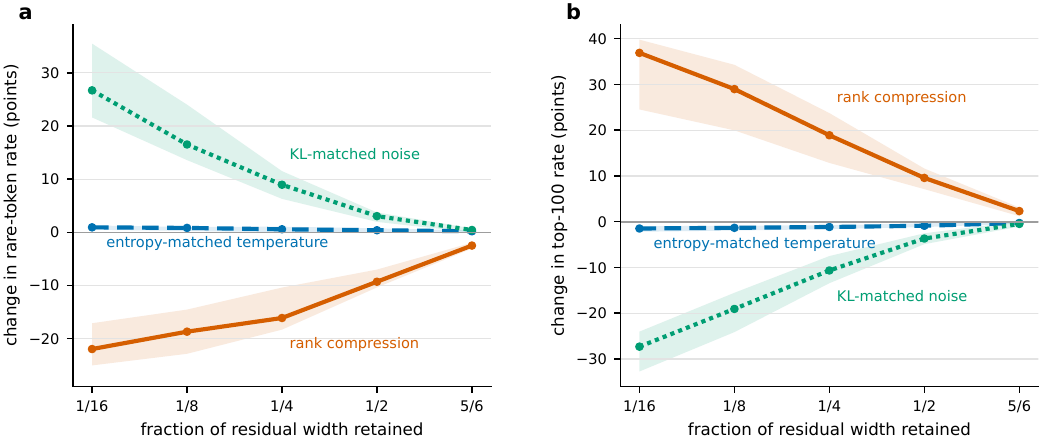}
  \caption{Change in generated-token frequency relative to the intact model. \textbf{(a)} Share outside the 1,000 most frequent types. \textbf{(b)} Share among the 100 most frequent types. Lines show cross-model medians over 21 models and bands show interquartile ranges. Low-rank reconstruction is compared with entropy-matched temperature and KL-matched isotropic noise.}
  \label{fig:generation-controls}
\end{figure*}

Figure~\ref{fig:generation-controls} compares the three interventions across retained widths.

As retained width decreases from $5D/6$ to $D/16$, the median reduction in the outside-top-1,000 share grows from $2.5$ to $22.0$ percentage points relative to intact generation. The median increase in the top-100 share grows from $2.3$ to $36.9$ points. Neither control produces this pattern. Temperature scaling barely changes either token-frequency share, while KL-matched noise shifts generation towards infrequent tokens. Matching average entropy or KL on held-out prefixes therefore does not reproduce the frequency shift caused by low-rank reconstruction. Appendix Table~\ref{tab:generation-half} summarizes the changes at half width.

We test whether the prefix-specific correction also reduces the frequency shift during generation. Table~\ref{tab:generation-refinement-summary} compares the methods using the same total number of directions. The prefix-specific correction reduces the excess generation of top-100 tokens in every model shown. It also increases the share outside the top 1,000, but this improvement is clear only for Pythia-410M. Appendix Table~\ref{tab:generation-refinement} gives the uncertainty intervals. The correction also lowers KL, so these results do not establish whether it preserves token frequencies better than an equally accurate fixed map.

\begin{table}[t]
\centering
\caption{Change in the top-100 share at equal measurement counts (percentage points).}
\label{tab:generation-refinement-summary}
\small
\begin{tabular}{@{}lrr@{}}
\toprule
Model & Fixed KL map & With correction \\
\midrule
GPT-2 & $+1.4$ & $-0.3$ \\
Pythia-410M & $+2.5$ & $-0.2$ \\
Qwen2.5-0.5B & $+7.4$ & $+0.4$ \\
\bottomrule
 \end{tabular}
\end{table}

Previous studies found larger errors on long-tail images and infrequent machine-translation sentences \citep{hooker2019compressed,ahia2021lowresource}. We find a related bias during generation: low-rank reconstruction favours frequent tokens, whereas noise matched to its average KL on held-out prefixes favours infrequent tokens. This bias is therefore not explained by average prediction error alone. Evaluating a reconstruction only by KL can miss a systematic reduction in the use of infrequent continuations.

\section{Discussion and Limitations}

Prior work finds narrow geometry around individual predictions and broader Jacobian-based geometry across inputs \citep{park2026softmax,sarkar2026causal,gurnee2026verbalizable}. Our results show how to use this variation to reduce the measurements needed for prediction, and why a shared map can fail even when its retained subspace contains accurate reconstructions.

\begin{itemize}[leftmargin=*,nosep]
  \item \textbf{Reconstruction depends on how a subspace is used.} Smaller subspaces can contain accurate reconstructions even when a shared map fails to find them (Appendix~\ref{app:coordinate-oracle}). The measured requirement therefore reflects both the retained directions and how the map assigns coordinates within them. It is not an intrinsic dimension of the model's states.
  \item \textbf{A rough prediction can guide which directions to read next.} A shared map with a prefix-specific correction preserves predictions with $23$--$25\%$ fewer state measurements than fitted fixed maps. This shows that part of the shared-map requirement comes from using the same directions for every prefix. Training for the corrected prediction further improves accuracy, even when the rough prediction becomes less accurate.
  \item \textbf{The important directions change with the prefix.} Most local output sensitivity lies in a few directions, but these directions differ even between prefixes followed by the same token. A low dimension around one prediction therefore does not identify a small subspace that works across a corpus.
  \item \textbf{Reconstruction changes vocabulary use as well as prediction error.} The tested low-rank maps favour frequent tokens during generation, and the correction reduces this shift. Average KL on held-out text does not fully describe how an approximation changes generated text.
\end{itemize}

Our results suggest testing better coordinates and prefix-dependent measurements before increasing the rank of a fixed reconstruction. The correction still requires the original state and output weights. An open question is whether the correction can be learned from the reduced state alone to obtain a smaller output head.

\subsubsection*{AI usage statement}

In this work, we have used AI tools all along the research process. The original idea and the research question were formulated by the authors, and submitted to a workshop where the paper has been rejected.
We used LLM to recenter the research question thanks to the feedback received from the workshop, and for an additional literature review as the core topic of the paper evolved rapidly in 2026.
We did not use LLM to establish the experimental plan, but we used LLM to verify and consolidate the coherence of the experimental plan.
We used LLM to write the code for the new experiments and the generation of the figures. The experimental code has been audited both by other AI tools and by the authors.
Regarding writing, we used LLM to help with reformulation, typo checking, and grammar checking. 
Regarding mathematics, we used LLM to figure out the most common notations and formalism in the literature. 
The proof of Proposition 1 is from the authors but we used LLM to verify the coherence and validity of the proof.

\bibliography{references}
\bibliographystyle{iclr2027_conference}

\appendix

\section{Linear Reduction Methods}\label{app:fisher-pca}

The four methods in Section~\ref{sec:measurement} use the same mean-preserving reconstruction. This appendix gives their constructions. Appendix~\ref{app:reproducibility} specifies the fitting and evaluation protocol.

\subsection{Mean-Preserving Reconstruction and PCA}

For fitting states $h(c_i)\in\mathbb R^D$, $i=1,\ldots,N$, define
\[
\begin{gathered}
\mu=\frac1N\sum_{i=1}^N h(c_i),
\qquad
x_i=h(c_i)-\mu,\\
R_k(h)=\mu+A_k(h-\mu),
\qquad
\operatorname{rank}(A_k)\leq k.
\end{gathered}
\]

Ordinary PCA uses the $k$ leading principal directions $V_k$ of the centred states:
\[
A_k=V_kV_k^\top,
\qquad
A_k\in\underset{\operatorname{rank}(A)\leq k}{\arg\min}
\sum_{i=1}^N\|x_i-Ax_i\|_2^2.
\]
This minimises state reconstruction error without considering the output distribution.

\subsection{Output-Fisher-Weighted PCA}

Output-Fisher-weighted PCA accounts for the effect of state errors on predictions. It uses the softmax Fisher geometry \citep{park2026softmax} in an activation-space construction related to Fisher-weighted low-rank approximation \citep{hsu2022weighted}.

For prefix $c$, let $p=p_\theta(\cdot\mid c)=\operatorname{softmax}(W_Uh(c)+b)$, with $b=0$ for models without an output bias. The output Fisher matrix is
\[
G(c)=W_U^\top\!\left[\operatorname{diag}(p)-pp^\top\right]W_U.
\]
For a small state perturbation $\delta$,
\[
D_{\mathrm{KL}}\!\left(
p_\theta(\cdot\mid c)
\,\middle\|\,
\operatorname{softmax}\!\left(W_U[h(c)+\delta]+b\right)
\right)
=
\frac12\delta^\top G(c)\delta
+O(\|\delta\|^3).
\]
The Fisher matrix therefore weights state errors by their local effect on the prediction. An output bias changes this metric through $p$.

We average over $N_G=4096$ sampled fitting prefixes, symmetrise the result and compute its eigendecomposition:
\[
\overline G_{\mathrm{fit}}
=\frac1{N_G}\sum_{i=1}^{N_G}G(c_i)
=Q\Lambda Q^\top.
\]
To stabilise the inverse, we floor the eigenvalues at $\epsilon=10^{-8}$ and define
\[
\begin{gathered}
\Lambda_\epsilon=\operatorname{diag}\bigl(\max(\lambda_1,\epsilon),\ldots,\max(\lambda_D,\epsilon)\bigr),
\qquad \overline G_{\mathrm{fit},\epsilon}=Q\Lambda_\epsilon Q^\top,\\
S=Q\Lambda_\epsilon^{1/2}Q^\top,
\qquad S^{-1}=Q\Lambda_\epsilon^{-1/2}Q^\top.
\end{gathered}
\]

We apply PCA to $y_i=Sx_i$. If $U_k$ contains their $k$ leading principal directions, the reconstruction map is
\[
A_k=S^{-1}U_kU_k^\top S.
\]
It projects in the weighted coordinates, then returns to the original coordinates.

This map solves
\[
A_k\in
\underset{\operatorname{rank}(A)\leq k}{\arg\min}
\sum_{i=1}^N
\bigl((I-A)x_i\bigr)^\top
\overline G_{\mathrm{fit},\epsilon}
\bigl((I-A)x_i\bigr).
\]
Indeed, the change of coordinates $y_i=Sx_i$ turns this objective into ordinary squared reconstruction error.

This construction uses both activation variation and output sensitivity. It is not equivalent to retaining the leading eigenvectors of the Fisher matrix alone. Its optimality also concerns the fixed quadratic objective above, not KL itself.

\subsection{Paired-Fisher and KL Training}

Both methods learn $A_k=UV^\top$, with $U,V\in\mathbb R^{D\times k}$. For the final-state survey, the factors start from output-Fisher-weighted PCA and the mean $\mu$ remains fixed. With $e_k(c_i)=h(c_i)-R_k(h(c_i))$, their objectives are
\[
\begin{aligned}
\mathcal L_{\mathrm{paired}}(U,V)
&=\frac1{2N}\sum_{i=1}^N e_k(c_i)^\top G(c_i)e_k(c_i),\\
\mathcal L_{\mathrm{KL}}(U,V)
&=\frac1N\sum_{i=1}^N\Delta_k(c_i).
\end{aligned}
\]
Paired-Fisher training uses each prefix's own Fisher matrix rather than the corpus average. KL training minimises the output distortion $\Delta_k$ defined in Section~\ref{sec:measurement}.

\subsection{Prefix-Specific Corrections}\label{app:candidate-method}

\paragraph{Correction.}

For a prefix $c$, write
\[
z=W_U R_k(h(c))+b,\qquad
\ell=W_U h(c)+b,
\]
and let $q=\operatorname{softmax}(z)$ and $p=\operatorname{softmax}(\ell)$. The candidate set $C$ contains the $m$ most likely tokens under $q$, not under the intact prediction or the observed next token.

We evaluate the original logits only for the candidates and apply
\[
\delta_y(h)=
\begin{cases}
\displaystyle
\ell_y-z_y+
\log\frac{\sum_{v\in C}\exp z_v}
{\sum_{v\in C}\exp\ell_v},
& y\in C,\\[6pt]
0,&y\notin C.
\end{cases}
\]
Thus, with $q(C)=\sum_{y\in C}q_y$, the refined probabilities are
\[
\widetilde q_y=
\begin{cases}
q(C)\,p(y\mid C),&y\in C,\\
q_y,&y\notin C.
\end{cases}
\]
The correction preserves the candidates' combined probability and every outside probability. Although $R_k$ is linear after centring, candidate selection and normalisation make $\delta$ nonlinear.

\paragraph{Effect on KL.}

The KL chain rule separates errors in the candidates' combined probability, their relative probabilities, and the relative probabilities outside the set. The correction removes the second term:
\[
D_{\mathrm{KL}}(p\|\widetilde q)
=
D_{\mathrm{KL}}(p\|q)
-
p(C)\,
D_{\mathrm{KL}}\!\left(
p(\cdot\mid C)\|q(\cdot\mid C)
\right).
\]
This follows by splitting the defining sum over $C$ and its complement. The correction cannot increase KL for a given reconstruction. It recovers the candidates' relative probabilities exactly, but leaves errors in their combined probability and all outside probabilities unchanged.

\paragraph{Training and selection.}

Writing $A_k=UV^\top$, we train the shared map on fitting prefixes $S_{\mathrm{fit}}$ by minimising
\[
\mathcal L_{\mathrm{refine}}(U,V)
=
\frac{1}{|S_{\mathrm{fit}}|}
\sum_{c\in S_{\mathrm{fit}}}
D_{\mathrm{KL}}\!\left(
p_\theta(\cdot\mid c)
\middle\|
p_{\mathrm{refined}}(\cdot\mid c)
\right).
\]
Candidates are recomputed from the current rough prediction but held fixed during each gradient evaluation. Gradients pass through their combined probability and the outside probabilities. No parameters are fitted during prediction.

The two-stage reconstruction and fixed-map controls use the final-state fitting settings in Appendix~\ref{app:reproducibility}. Inputs are standardised, decoder columns have unit norm, and the gradient norm is clipped at 1.

At each rank, we select the smallest candidate count in $\{32,64\}$ that passes on the full validation set. If neither passes, we select the count with lower validation KL. We then select the smallest passing first-stage rank. Passing fixed-map configurations are also selected on validation before testing.

\section{Proof of Proposition~\ref{prop:local-global-fisher}}\label{app:formal-local-global}

For prefix $c_i$, let $p_i=p_\theta(\cdot\mid c_i)$. Its output Fisher matrix is
\[
G_i=W_U^\top
\left[\operatorname{diag}(p_i)-p_ip_i^\top\right]W_U.
\]
For a nonzero positive semidefinite matrix $M$, its participation rank is
\[
\operatorname{PR}(M)
=\frac{\operatorname{tr}(M)^2}{\operatorname{tr}(M^2)}.
\]

\paragraph{Proposition~\ref{prop:local-global-fisher} (restated).}
For every width $D\geq1$ and every $\eta>0$, there is a biasless, full-support softmax model with $D$ prefixes such that every local Fisher matrix has exact rank $D$, while
\[
\operatorname{PR}(G_i)<1+\eta
\quad\text{for every }i,
\qquad
\operatorname{PR}\!\left(\frac1D\sum_{i=1}^D G_i\right)>D-\eta.
\]

\paragraph{Proof.}
We construct a model whose sensitivity concentrates along a different coordinate for each prefix. Averaging over the prefixes then distributes sensitivity across all coordinates.

Use $D+1$ tokens, indexed by $0,\ldots,D$, and no output bias. The unembedding rows are $w_0=0$ and $w_j=e_j$ for $j=1,\ldots,D$, where $e_j$ is the $j$-th standard basis vector of $\mathbb R^D$.

First, every full-support output distribution gives a Fisher matrix of exact rank $D$. To see this, let
\[
G_p=W_U^\top[\operatorname{diag}(p)-pp^\top]W_U.
\]
For any $v\in\mathbb R^D$,
\[
v^\top G_pv
=
\operatorname{Var}_{Y\sim p}\!\left((W_Uv)_Y\right).
\]
Because every token has positive probability, this variance is zero only when all entries of $W_Uv=(0,v_1,\ldots,v_D)$ are equal. This requires $v=0$, so $G_p$ is positive definite and has rank $D$.

Now choose a positive scalar $M$. For prefix $c_i$, set
\[
h(c_i)_i=0,
\qquad
h(c_i)_j=-M\quad(j\neq i).
\]
At every finite $M$, all softmax probabilities are positive, so every $G_i$ retains exact rank $D$.

As $M\to\infty$, the prediction at prefix $c_i$ assigns probability $1/2$ to token $0$, probability $1/2$ to token $i$, and vanishing probability to the other tokens. Therefore,
\[
G_i\longrightarrow\frac14e_ie_i^\top,
\qquad
\frac1D\sum_{i=1}^D G_i
\longrightarrow
\frac1{4D}I_D.
\]
The corresponding participation ranks approach $1$ and $D$.

Participation rank is continuous at these nonzero limits. Since there are finitely many prefixes, a sufficiently large finite $M$ gives both required inequalities while preserving exact rank $D$ for every local matrix. \hfill$\square$

The proposition separates local and corpus-average participation ranks. It does not establish a lower bound on the reconstruction rank needed at a nonzero KL tolerance.

\section{Experimental Protocol}\label{app:reproducibility}

All scripts needed to reproduce the experiments will be released in a public repository.

\subsection{Models}

Table~\ref{tab:survey-models} lists the 21 models from nine families, with widths from 512 to 4,096. The exact model version is recorded for every experiment.

\begin{table*}[t]
\centering
\caption{Models in the main experiments.}
\label{tab:survey-models}
\small
\setlength{\tabcolsep}{5pt}
\begin{tabular}{@{}lp{0.55\textwidth}p{0.25\textwidth}@{}}
\toprule
Family & Models & Widths $D$ \\
\midrule
GPT-2 & GPT-2; GPT-2 Medium & 768; 1,024 \\
Pythia & 70M; 160M; 410M; 1.4B; 2.8B; 6.9B & 512; 768; 1,024; 2,048; 2,560; 4,096 \\
Qwen2.5 & 0.5B; 1.5B; 3B; 7B & 896; 1,536; 2,048; 3,584 \\
Qwen3 & 0.6B & 1,024 \\
Qwen3.5 & 0.8B; 2B; 4B & 1,024; 2,048; 2,560 \\
SmolLM2 & 360M & 960 \\
SmolLM3 & 3B & 2,048 \\
LFM2 & 350M & 1,024 \\
Gemma 4 & E2B; E4B & 1,536; 2,560 \\
\bottomrule
\end{tabular}
\end{table*}

\subsection{Data and Splits}

The main corpus is the training split of WikiText-103 (\path{Salesforce/wikitext}, \path{wikitext-103-v1}). Additional datasets are FineWeb-Edu (\path{HuggingFaceFW/fineweb-edu}), the full Pile validation set, and its GitHub documents (\path{mit-han-lab/pile-val-backup}). For each corpus, we retain the first 450 documents containing at least 2,500 characters and shuffle them with a fixed random seed. We assign 300 documents to fitting, 75 to validation, and 75 to testing. We take at most three non-overlapping blocks of 513 tokens from each document. No block crosses a document boundary. We define token-frequency groups from the validation split.

\subsection{Map Fitting}

The mean state and PCA basis are computed from all tokens in the fitting set. We estimate the output Fisher metric from 4,096 states in that set, sampled with seed 0. 

For final-state KL fitting, we train from Fisher-PCA for up to 4,900 Adam steps with 512 sampled fitting states per step. At every rank, we fit learning rates $10^{-4}$ and $10^{-5}$ and select the rate and checkpoint by KL on 4,096 fixed validation states. We check validation every 100 steps and stop after 12 checks without an improvement greater than $10^{-6}$. The initial map remains eligible. This procedure applies to Figure~\ref{fig:requirement-scale}, the repeated-pool, corpus, transfer and KL entropy controls, and the two-stage comparisons. Paired-Fisher uses the same settings, with its own objective for training and selection. Table~\ref{tab:refit} reports the selected fits.

Table~\ref{tab:fitting-exceptions} lists the other fitting settings. All use Adam and patience 12. The offset control selects checkpoints using the objective being trained. The longer depth check covers GPT-2, Pythia-410M and Qwen2.5-0.5B at all three intermediate depths. Figure~\ref{fig:depth-frontier} uses 300-step trained values where available and PCA elsewhere, with the final-state survey fits at the output.

\begin{table}[htbp]
\centering
\caption{Fitting settings that differ from the final-state protocol.}
\label{tab:fitting-exceptions}
\footnotesize
\begin{tabular}{@{}p{0.17\linewidth}p{0.14\linewidth}p{0.22\linewidth}p{0.13\linewidth}p{0.22\linewidth}@{}}
\toprule
Experiment & Start & Maximum steps / batch & Learning rate & Validation checks \\
\midrule
Free offset & PCA and Fisher-PCA & 800 / 64 states & $10^{-4}$ & Every 25 steps \\
Intermediate layers & PCA & 300 / 2 or 4 blocks & $10^{-4}$ & Every 25 steps \\
Longer depth check & PCA & 4,900 / one 512-token block & $10^{-4}$, $10^{-5}$ & 8 fixed blocks every 100 steps \\
\bottomrule
\end{tabular}
\end{table}

We test ranks obtained from the following fractions of model width:
\[
\left\{\tfrac12,\tfrac{7}{12},\tfrac23,0.70,0.75,0.80,\tfrac56,\tfrac78,\tfrac{11}{12},\tfrac{23}{24},1\right\}D.
\]
Fractions are rounded to integer ranks. Not every rank is fitted in every experiment; the evaluated points are recorded with the results. Comparisons with prefix-specific corrections include additional ranks. For the final-state survey, a first passing rank means that the validation-selected fit's mean test KL is within tolerance. We report its interval separately. For two-stage comparisons, passing configurations are selected on validation before testing.

\subsection{Evaluation}

After selecting the map on the validation set, we apply it to every token in the 75 test documents. The reported KL is the average across these tokens. To estimate uncertainty, we resample the 75 documents with replacement 1,000 times and recompute the average. The middle 95\% of these values gives the reported interval.

We also test whether the result depends on which articles are selected. For GPT-2, Pythia-410M, and Qwen2.5-0.5B, we repeat the 4,900-step fitting procedure at both learning rates on three non-overlapping sets of 450 WikiText articles.

Models run in float32 except for Pythia-6.9B, Qwen2.5-7B, and Gemma-4-E4B, which run in bfloat16. We fit all maps in float32. Runs used an NVIDIA H100 or an Apple M4 Max.

\section{Additional Width Requirement Results}\label{app:additional-results}

These experiments test whether the measured requirement changes with depth, fitting choices, training stage or text distribution. Appendix~\ref{app:reproducibility} specifies the fitting procedure for each experiment.

\subsection{Requirement Across Depth}

Table~\ref{tab:depth-results} gives the individual results for Section~\ref{sec:depth-requirement}, using one document split and one seed. Intermediate layers often tolerate lower ranks than the output, with exceptions such as Pythia-6.9B. Increasing fitting to 4,900 updates and selecting between two learning rates lowers KL but leaves all nine checked crossings unchanged, marked by daggers in the table.

The earliest layers are not the easiest to compress. For ten of the smaller models, we also measure at one-eighth depth. At half width, KL is higher there than at one-quarter depth in 8 of the 10 models, with GPT-2 and GPT-2 Medium as the exceptions. This check is separate from the 21-model curves.

\begin{table*}[t]
\centering
\caption{First passing fraction across depth, shown as PCA / KL training. Daggers mark intermediate-layer crossings also confirmed with 4,900 updates.}
\label{tab:depth-results}
\label{tab:depth-check}
\footnotesize
\setlength{\tabcolsep}{7pt}
\begin{tabular}{@{}lcccc@{}}
\toprule
Model & 1/4 & 1/2 & 3/4 & Output \\
\midrule
GPT-2 & .67 / .42$^\dagger$ & .67 / .67$^\dagger$ & .70 / .67$^\dagger$ & .80 / .67 \\
GPT-2 Medium & .67 / .50 & .67 / .67 & .67 / .67 & .80 / .67 \\
Pythia-70M & .80 / .75 & .83 / .80 & .83 / .80 & .83 / .70 \\
Pythia-160M & .75 / .67 & .80 / .70 & .80 / .70 & .80 / .67 \\
Pythia-410M & .67 / .67$^\dagger$ & .67 / .67$^\dagger$ & .75 / .70$^\dagger$ & .88 / .75 \\
Pythia-1.4B & .50 / .50 & .67 / .67 & .75 / .75 & .83 / .70 \\
Pythia-2.8B & .50 / .42 & .67 / .67 & .80 / .80 & .80 / .67 \\
Pythia-6.9B & .75 / .75 & .83 / .83 & .83 / .83 & .75 / .67 \\
Qwen2.5-0.5B & .67 / .50$^\dagger$ & .50 / .42$^\dagger$ & .67 / .67$^\dagger$ & .88 / .80 \\
Qwen2.5-1.5B & .67 / .50 & .50 / .50 & .67 / .50 & .88 / .75 \\
Qwen2.5-3B & .67 / .67 & .50 / .42 & .50 / .50 & .88 / .75 \\
Qwen2.5-7B & .50 / .50 & .67 / .67 & .50 / .50 & .80 / .70 \\
Qwen3-0.6B & .67 / .67 & .50 / .50 & .67 / .67 & .83 / .75 \\
SmolLM2-360M & .67 / .67 & .50 / .42 & .67 / .67 & .88 / .80 \\
LFM2-350M & .67 / .67 & .67 / .67 & .75 / .75 & .83 / .75 \\
Qwen3.5-0.8B & .50 / .42 & .42 / .42 & .70 / .67 & .80 / .67 \\
Qwen3.5-2B & .42 / .33 & .42 / .33 & .67 / .67 & .75 / .58 \\
Qwen3.5-4B & .42 / .33 & .33 / .25 & .67 / .67 & .70 / .58 \\
Gemma-4-E2B & .67 / .67 & .50 / .42 & .67 / .67 & .80 / .75 \\
Gemma-4-E4B & .67 / .67 & .92 / .92 & .67 / .67 & .80 / .70 \\
SmolLM3-3B & .42 / .33 & .42 / .33 & .75 / .75 & .88 / .75 \\
\bottomrule
 \end{tabular}
\end{table*}

\subsection{Shared-Rank Controls}

We ask whether the high measured requirement comes from the fitting method, the selected articles, or the constraint that the reconstruction preserve the mean. Table~\ref{tab:refit} gives the selected KL fits behind Table~\ref{tab:method-comparison}. Table~\ref{tab:dimension-comparison} compares their requirement with activation and sensitivity dimensions for GPT-2. These measurements describe different objects: a low activation or local Fisher dimension does not determine the rank attained by a fitted shared map.

\begin{table}[t]
\centering
\caption{Different dimension measurements for GPT-2 ($D=768$). The first four use validation-stream states; the last uses the disjoint-article fitting protocol.}
\label{tab:dimension-comparison}
\small
\begin{tabular}{@{}lr@{}}
\toprule
Measurement & Dimension \\
\midrule
Directions containing 90\% of activation variance & 2 \\
Intrinsic dimension (TwoNN) & 18 \\
Directions containing 90\% of one prefix's Fisher trace (median) & 151 \\
Directions containing 90\% of the average Fisher trace (4,096 prefixes) & 494 \\
First passing rank of the shared KL-trained map & 512 \\
\bottomrule
\end{tabular}
\end{table}

\begin{table}[t]
\centering
\caption{Selected KL fits at the first passing rank. All improve on their initialization.}
\label{tab:refit}
\small
\begin{tabular}{@{}lrr@{}}
\toprule
Model & $k/D$ & Test KL \\
\midrule
GPT-2 & 512/768 & 0.0360 \\
GPT-2 Medium & 683/1024 & 0.0370 \\
Pythia-70M & 358/512 & 0.0435 \\
Pythia-160M & 512/768 & 0.0442 \\
Pythia-410M & 768/1024 & 0.0460 \\
Pythia-1.4B & 1434/2048 & 0.0420 \\
Pythia-2.8B & 1707/2560 & 0.0462 \\
Pythia-6.9B & 2731/4096 & 0.0349 \\
Qwen2.5-0.5B & 717/896 & 0.0372 \\
Qwen2.5-1.5B & 1152/1536 & 0.0482 \\
Qwen2.5-3B & 1536/2048 & 0.0439 \\
Qwen2.5-7B & 2509/3584 & 0.0417 \\
Qwen3-0.6B & 768/1024 & 0.0382 \\
SmolLM2-360M & 768/960 & 0.0399 \\
LFM2-350M & 768/1024 & 0.0394 \\
Qwen3.5-0.8B & 683/1024 & 0.0415 \\
Qwen3.5-2B & 1195/2048 & 0.0442 \\
Qwen3.5-4B & 1493/2560 & 0.0336 \\
Gemma-4-E2B & 1152/1536 & 0.0407 \\
Gemma-4-E4B & 1792/2560 & 0.0446 \\
SmolLM3-3B & 1536/2048 & 0.0411 \\
\bottomrule
 \end{tabular}
\end{table}

All selected fits use 4,900 updates except Pythia-160M, which uses 2,600. GPT-2, GPT-2 Medium and Pythia-160M select learning rate $10^{-4}$, and all others select $10^{-5}$.

Table~\ref{tab:shared-rank-controls} reports the repeated article samples described in Appendix~\ref{app:reproducibility}. The test-mean crossing is unchanged for each model. The upper document interval gives the same crossing except for one Pythia-410M pool. Separately, allowing a learned offset instead of preserving the mean changes KL by at most $0.003$ nats across the 21 models.

\begin{table*}[h]
\centering
\caption{Results across three disjoint article pools. Ranges show variation between pools; \emph{Interval} uses the document-bootstrap upper bound.}
\label{tab:shared-rank-controls}
\small
\setlength{\tabcolsep}{3pt}
\begin{tabular}{@{}lrrr@{}}
\toprule
Model & Half-width KL & Point crossing & Interval crossing \\
\midrule
GPT-2 & 0.082--0.086 & 0.667 & 0.667 \\
Pythia-410M & 0.150--0.155 & 0.750 & 0.750--0.800 \\
Qwen2.5-0.5B & 0.173--0.175 & 0.800 & 0.800 \\
\bottomrule
 \end{tabular}
\end{table*}

The high shared requirement is therefore not specific to one selection of articles.

\paragraph{Output entropy.}
We test whether differences in confidence account for the requirement. For GPT-2 with KL fitting, temperatures $0.5$, $0.7$, $1$, $1.4$, and $2$ give first passing fractions $0.75$, $2/3$, $2/3$, $7/12$, and $0.50$. The tolerance therefore has to be interpreted at the specified temperature. Matching GPT-2, Pythia-410M and Qwen2.5-0.5B to the same mean output entropy gives fractions $2/3$, $0.80$, and $0.80$. In a separate 21-model control, refitting Fisher-PCA at a common entropy leaves 15 crossings unchanged, moves five by one grid step, and moves Pythia-160M by four. Confidence affects the numerical requirement, but matching it does not remove the need for a broad shared map.

\subsection{Training Stage}

We test whether the high shared requirement develops during pretraining and whether it changes alongside local Fisher rank. If falling local rank indicated that states were becoming easier to reconstruct, the shared requirement should fall too.

\begin{figure*}[t]
  \centering
  \includegraphics[width=0.88\textwidth]{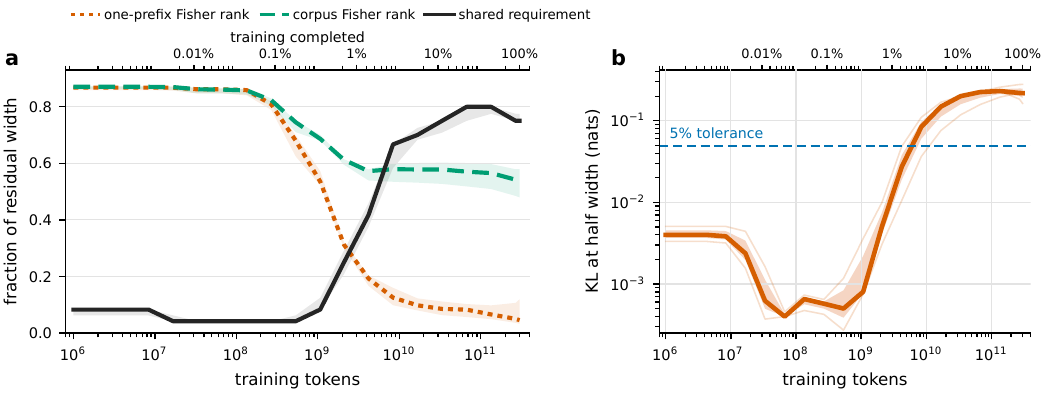}
  \caption{Local and shared dimensions during Pythia pretraining. \textbf{(a)} One-prefix Fisher rank, corpus Fisher rank, and shared requirement. \textbf{(b)} KL at half width. Lines and bands show cross-model medians and interquartile ranges; faint lines show individual models. Each checkpoint is measured once.}
  \label{fig:training-emergence}
\end{figure*}

Figure~\ref{fig:training-emergence} reports measurements at 20 checkpoints from three Pythia models. At each checkpoint, we measure prediction loss, Fisher rank for individual prefixes and for the corpus, and shared requirement. We measure the shared requirement using output-Fisher-weighted PCA. Each checkpoint is measured once. The shared requirement rises while the Fisher rank around individual predictions falls.

SmolLM3-3B remains at $80\%$ shared width between $3.8\times10^{11}$ and $1.1\times10^{13}$ training tokens while its corpus Fisher rank falls from $47\%$ to $30\%$, but these later checkpoints do not test the early Pythia trajectory.

Predictions become more confident during training, which could explain the falling local Fisher rank. We repeat the Pythia measurements at matched output entropy to check this. Local participation rank then remains between 3 and 8, indicating that growing confidence explains much of the original decline. The shared requirement still rises from about $0.04D$ at step 128 to $0.80D$ from step 16,000. The earliest checkpoint requires a matched temperature of $0.12$ and is not representative of normal inference. The control supports a growing shared requirement during training, not a confidence-independent collapse of local rank.

\subsection{Text Distribution}

\begin{figure}[t]
  \centering
  \includegraphics[width=\linewidth]{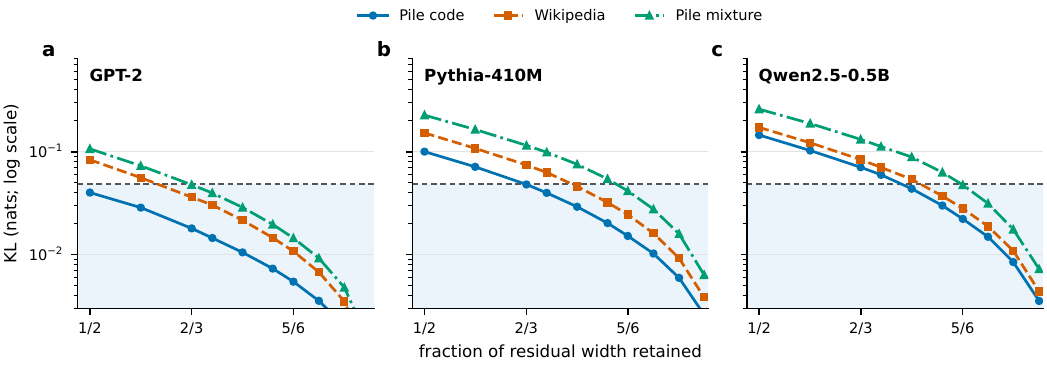}
  \caption{KL by retained width for three text distributions. Each map is fitted and tested on disjoint documents from the same corpus.}
  \label{fig:corpus-difficulty}
\end{figure}

To test whether the requirement is specific to WikiText-103, Figure~\ref{fig:corpus-difficulty} compares GPT-2, Pythia-410M and Qwen2.5-0.5B on Pile code, WikiText-103 and the mixed Pile. We use the final-state fitting procedure with disjoint documents within each corpus. Code has the lowest requirement. The mixed Pile requires at least as much width as Wikipedia, with a tie for GPT-2.

Similar required ranks need not imply interchangeable maps. Table~\ref{tab:domain-transfer} compares fitting on the test corpus with transfer from Wikipedia without refitting. Wikipedia maps transfer poorly even to code, although code requires less width when fitted directly.

\begin{table*}[h]
\centering
\caption{In-corpus fitting versus transfer from Wikipedia. KL is evaluated at $5D/6$; crossing columns give the first passing width fraction.}
\label{tab:domain-transfer}
\footnotesize
\setlength{\tabcolsep}{4pt}
\begin{tabular}{@{}llrrrr@{}}
\toprule
& & \multicolumn{2}{c}{KL at $5D/6$} & \multicolumn{2}{c}{First passing fraction} \\
\cmidrule(lr){3-4}\cmidrule(lr){5-6}
Model & Test corpus & In-corpus & Transfer & In-corpus & Transfer \\
\midrule
GPT-2 & Pile mixture & 0.014 & 0.036 & 0.667 & 0.799 \\
GPT-2 & Pile code & 0.005 & 0.051 & 0.500 & 0.875 \\
Pythia-410M & Pile mixture & 0.042 & 0.089 & 0.833 & 0.917 \\
Pythia-410M & Pile code & 0.015 & 0.141 & 0.667 & 0.958 \\
Qwen2.5-0.5B & Pile mixture & 0.048 & 0.127 & 0.834 & 0.959 \\
Qwen2.5-0.5B & Pile code & 0.022 & 0.252 & 0.750 & $>23/24$ \\
\bottomrule
 \end{tabular}
\end{table*}

The required rank depends on the text distribution, and a reconstruction fitted on one corpus does not reliably preserve predictions on another.

\section{Sensitivity and Reconstruction Controls}\label{app:robustness}

\subsection{Prefix-specific reconstruction errors}\label{app:prefix-specific-errors}

The experiment in Section~\ref{sec:trained-models} uses 103,424 test positions each for GPT-2 and Pythia-410M, and 103,936 for Qwen2.5-0.5B. At half width, we keep each removed vector fixed and score it with its own Fisher matrix or a reassigned matrix. Reassignment is either unrestricted or limited to the same entropy quintile and target-frequency class, with three repetitions per control.

For GPT-2, Pythia-410M and Qwen2.5-0.5B, respectively, the original matrices give mean estimates of $0.168$, $0.287$ and $0.329$ nats. Matrices from prefixes with similar entropy and token frequency give $0.050$, $0.089$ and $0.101$ nats. The Spearman correlation with measured KL is $0.94$--$0.998$ for the original matrices, $0.64$--$0.79$ for similar-prefix replacements and $0.28$--$0.40$ for unrestricted replacements.

Matching entropy and token frequency therefore does not explain the larger effect under the original prefix's Fisher matrix.

\FloatBarrier
\subsection{Local-subspace overlap and target diversity}\label{app:local-subspace}

The measurements in Section~\ref{sec:trained-models} use 40 token sequences from the WikiText-103 validation stream, each providing 512 next-token positions, for 20,480 positions in total. Each prefix runs from the start of its sequence to the token immediately before the predicted position. We exclude states whose norm exceeds five times the median over these positions. From the remaining positions, we sample 4,096 prefixes uniformly without replacement, or 1,024 for the widest models, without restricting the observed next-token type. This is the corpus sample. In the fixed-count comparison, GPT-2 uses 256 prefixes: 256 occurrences of one token type or four occurrences of each of 64 types, for example.

\begin{figure}[ht]
  \centering
  \includegraphics[width=0.86\textwidth]{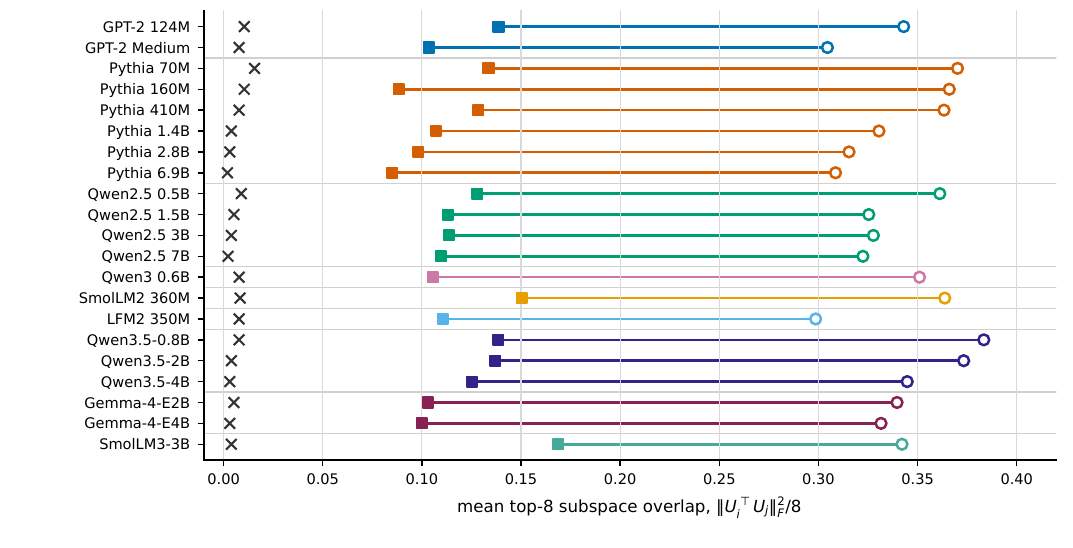}
  \caption{Top-eight local Fisher subspace overlap across 21 models. Hollow circles compare prefixes with the same target token; squares compare prefixes with different target tokens in the same frequency class; crosses show random-subspace overlap. Lines join measurements from the same model. Mean same-target and different-target overlap is $0.34$ and $0.12$, respectively.}
  \label{fig:local-overlap}
\end{figure}

Figure~\ref{fig:local-overlap} compares the eight leading Fisher directions between prefixes across 21 models. An overlap score of 1 means identical subspaces. The mean score is $0.34$ for prefixes followed by the same token and $0.12$ for different tokens in the same frequency group. Both exceed the random-subspace baseline. Token identity therefore influences the sensitive directions, but does not determine them.

\begin{figure}[ht]
  \centering
  \includegraphics[width=0.86\textwidth]{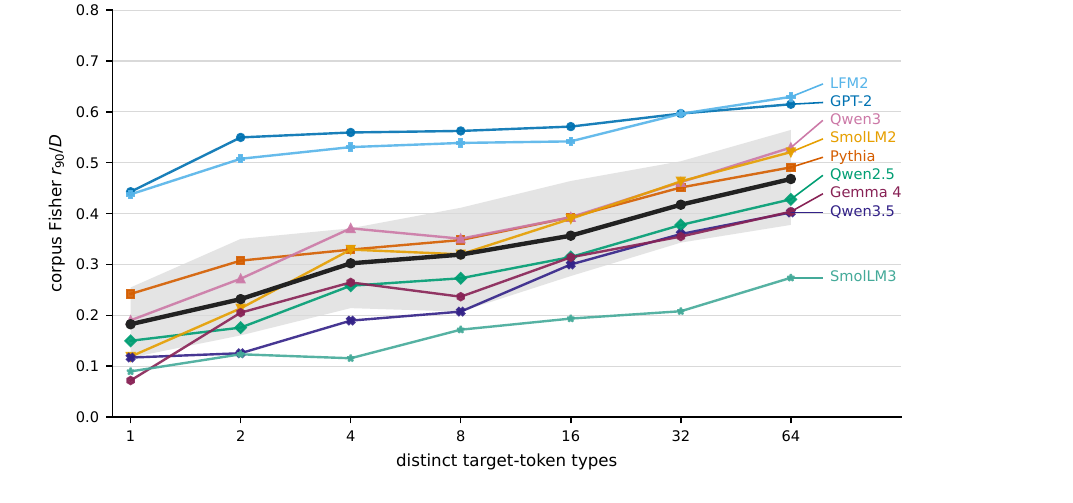}
  \caption{Corpus-average output Fisher rank as target-token diversity increases. Each coloured line is a family median; the black line and grey band show the median and interquartile range across all 21 models. The prefix count is fixed within each model (64--256 depending on width). Values are fractions of model width.}
  \label{fig:target-diversity}
\end{figure}

Combining more token types can also increase the number of prefixes. To separate these effects, Figure~\ref{fig:target-diversity} varies the number of observed next-token types while keeping the prefix count fixed, with 64--256 prefixes depending on the model. Combining more token types generally increases the number of directions needed to capture 90\% of the average Fisher sensitivity. This growth therefore persists without increasing the number of prefixes being averaged.

\subsection{Coordinates in a Fixed Subspace}\label{app:coordinate-oracle}

Reconstruction may fail because the retained subspace is too small or because the encoder chooses inaccurate coordinates within it. We distinguish these possibilities by keeping the half-width Fisher-PCA decoder and output head fixed and comparing five ways of choosing coordinates. Table~\ref{tab:coordinate-oracle} evaluates them on the same 2,048 held-out positions. Shared encoders use separate fitting articles; the in-sample linear fit and per-position fit deliberately use these evaluation positions and are oracle diagnostics.

\begin{table}[h]
\centering
\caption{Mean KL in the same half-width subspace. Oracle rows do not test generalization.}
\label{tab:coordinate-oracle}
\small
\begin{tabular}{@{}lrrr@{}}
\toprule
Coordinates & GPT-2 & Pythia-410M & Qwen2.5-0.5B \\
\midrule
Fisher-PCA projection & .155 & .299 & .322 \\
Shared linear encoder, separate articles & .093 & .194 & .211 \\
One-hidden-layer encoder, separate articles & .085 & .188 & .203 \\
Linear encoder fitted on evaluation positions & .034 & .022 & .028 \\
Separate coordinates for each position & .018 & .017 & .022 \\
\bottomrule
\end{tabular}
\end{table}

The per-position fit is checked for convergence, but the conclusion needs only its achieved KL, not proof of a global optimum. Its mean passes in every model; this does not mean every position passes. PCA decoders give the same qualitative result. These experiments show that poor shared encoding can explain failure even when the subspace contains accurate reconstructions.

\subsection{Candidate Scores and the Remaining Vocabulary}\label{app:candidate-analysis}

Do directions that distinguish likely tokens also preserve their combined probability? On 4,096 held-out positions, we retain 15 directions from differences between the unembedding rows of the intact top 16 tokens. Their relative logits remain exact, but mean KL is $2.4$--$3.0$. Lost candidate mass accounts for $80$--$87\%$ of this error, with $89$--$94\%$ of leaked mass going to tokens whose intact probability is below $10^{-4}$. Exact ranking alone does not preserve the distribution.

For half-width KL-trained maps, we use the decomposition in Appendix~\ref{app:candidate-method} with the intact top 32 tokens for GPT-2 and top 64 for Pythia-410M and Qwen2.5-0.5B. Errors in their relative probabilities account for $51\%$, $71\%$ and $72\%$ of KL, respectively. The decomposition has nonnegative terms, unlike partial sums of tokenwise KL. These percentages describe output error, not a decomposition of the state. Candidate distinctions account for much of the error, but candidate mass and the remaining vocabulary still matter.

\subsection{Self-Selected Candidates}

Table~\ref{tab:adaptive-comparison} compares validation-selected configurations on the full held-out articles. Candidates come from the rough prediction. Counts include the coarse coordinates and extra relative scores, which require the original state.

\begin{table}[h]
\centering
\caption{Measurements needed by validation-selected configurations, confirmed on test. Corrections are applied after ordinary KL training or included during training. KL and 95\% document intervals refer to the latter.}
\label{tab:adaptive-comparison}
\footnotesize
\setlength{\tabcolsep}{4pt}
\begin{tabular}{@{}lrrrl@{}}
\toprule
Model & Fixed map & \shortstack{Correction\\after training} & \shortstack{Trained with\\correction} & Final KL \\
\midrule
GPT-2 & 511 & 415 & 320+63 & 0.045 [0.043, 0.047] \\
Pythia-410M & 768 & 628 & 512+63 & 0.042 [0.040, 0.044] \\
Qwen2.5-0.5B & 717 & 586 & 523+31 & 0.045 [0.043, 0.048] \\
\bottomrule
 \end{tabular}
\end{table}

For GPT-2, a fixed map with 479 measurements has test KL $0.048$ but validation KL $0.050$, above tolerance. Table~\ref{tab:adaptive-comparison} therefore reports the 511-measurement fixed map selected on validation, rather than treating the test-mean crossing as a validation-selected configuration.

The controls distinguish selection from adding width. In the Fisher-PCA experiment, adding one fixed candidate set recovers only $17$--$29\%$ of the gain from changing the set with the prefix. Self-selected candidates overlap the intact set by roughly $0.8$--$0.9$ at the useful ranks, but oracle candidates still give lower KL. At quarter width, overlap falls to $0.66$--$0.72$ and most of the gain disappears.

Training with the correction reduces the required measurements in every model, even though the rough prediction becomes less accurate. At half width, its KL rises from $0.085$ to $0.093$, $0.156$ to $0.183$, and $0.183$ to $0.213$, respectively, while refined KL improves. Standalone accuracy is therefore not the best objective for the first stage. Pythia's correction after ordinary half-width KL training has test mean $0.048$, but fails on validation and by its upper interval.

\FloatBarrier
\section{Generation Protocol and Results}\label{app:generation}

\subsection{Matched Controls}\label{app:generation-controls}

For each of the 21 models, we generate 128 tokens from the same 200 held-out WikiText-103 prefixes of 64 tokens. We use nucleus sampling ($p=0.9$, temperature $1$), three seeds shared across interventions, and retained fractions $1/16$, $1/8$, $1/4$, $1/2$, and $5/6$. Token frequencies come from the WikiText-103 validation stream.

To test whether uncertainty or error magnitude explains the frequency shift, we calibrate the intact model's temperature to match the reconstruction's mean entropy, and isotropic final-state noise to match its mean KL. Calibration is separate for each model and rank. These settings remain fixed during generation, so matching applies to the calibration text, not to the prefixes each intervention later generates.

Table~\ref{tab:generation-half} reports the median frequency changes at half width across the 21 models.

\begin{table}[h]
\centering
\caption{Changes at half width, in percentage points relative to intact generation.}
\label{tab:generation-half}
\small
\begin{tabular}{@{}lrr@{}}
\toprule
Intervention & Outside top 1,000 & Inside top 100 \\
\midrule
Low-rank reconstruction & $-9.3$ & $+9.6$ \\
Entropy-matched temperature & $+0.4$ & $-0.9$ \\
KL-matched isotropic noise & $+3.0$ & $-3.7$ \\
\bottomrule
\end{tabular}
\end{table}

Neither matched control reproduces the shift towards frequent tokens.

\subsection{Prefix-Specific Corrections}

Using the generation settings of Appendix~\ref{app:generation-controls}, we test the validation-selected configurations in Table~\ref{tab:adaptive-comparison}: $(k,m)=(320,64)$ for GPT-2, $(512,64)$ for Pythia-410M, and $(523,32)$ for Qwen2.5-0.5B. Each is compared with a fixed KL-trained map using $k+m-1$ measurements.

Table~\ref{tab:generation-refinement} reports changes from intact generation. Intervals use 10,000 bootstrap samples of the 200 prompts, retaining all three seeds and pairing methods within each prompt.

\begin{table}[h]
\centering
\caption{Generated-token frequency changes with 95\% prompt-bootstrap intervals, in percentage points. The fixed KL map and two-stage reconstruction have equal measurement counts.}
\label{tab:generation-refinement}
\small
\begin{tabular}{@{}llrr@{}}
\toprule
Model & Method & Top 100 & Outside top 1,000 \\
\midrule
GPT-2 & Fisher PCA & +7.8 [+6.6, +8.9] & -7.3 [-8.3, -6.3] \\
GPT-2 & Fixed KL & +1.4 [+0.3, +2.4] & -1.5 [-2.4, -0.6] \\
GPT-2 & With correction & -0.3 [-0.9, +0.2] & -0.7 [-1.2, -0.2] \\
Pythia-410M & Fisher PCA & +7.9 [+6.5, +9.3] & -6.7 [-8.0, -5.4] \\
Pythia-410M & Fixed KL & +2.5 [+1.3, +3.7] & -1.1 [-2.2, +0.0] \\
Pythia-410M & With correction & -0.2 [-0.8, +0.4] & +0.2 [-0.5, +0.9] \\
Qwen2.5-0.5B & Fisher PCA & +15.6 [+13.8, +17.3] & -8.2 [-9.2, -7.2] \\
Qwen2.5-0.5B & Fixed KL & +7.4 [+6.0, +8.9] & +1.4 [+0.3, +2.5] \\
Qwen2.5-0.5B & With correction & +0.4 [-0.7, +1.7] & +0.5 [-0.3, +1.4] \\
\bottomrule
 \end{tabular}
\end{table}

The correction reduces the top-100 shift relative to the fixed map in every model, with all paired intervals excluding zero. The improvement outside the top 1,000 is clear only in Pythia-410M. Fixed maps with the nearest KL also favour frequent tokens more, but their KL remains slightly higher. These results establish reduced frequency bias at equal measurement count, not superiority at equal KL or equivalence to intact generation.

\subsection{Repetition}

To check whether repeated phrases explain the frequency shift, Table~\ref{tab:generation-repetition} compares intact and half-width generation. A continuation is repetitive if any four-token sequence appears at least three times. Distinct-4 is the number of distinct four-token sequences divided by their total count, pooled across continuations.

\begin{table}[h]
\centering
\caption{Repetition and Distinct-4, shown as intact $\rightarrow$ half width.}
\label{tab:generation-repetition}
\small
\begin{tabular}{@{}lcc@{}}
\toprule
Model & Repetitive continuations & Distinct-4 \\
\midrule
GPT-2 & $0.35 \rightarrow 0.28$ & $0.86 \rightarrow 0.90$ \\
Pythia-410M & $0.41 \rightarrow 0.42$ & $0.86 \rightarrow 0.84$ \\
Qwen2.5-0.5B & $0.57 \rightarrow 0.56$ & $0.78 \rightarrow 0.79$ \\
\bottomrule
\end{tabular}
\end{table}

At half width, the frequency shift occurs without a consistent increase in repetition. At $D/16$, however, Pythia and Qwen become strongly repetitive, so their frequency shifts cannot be separated from this deterioration.

\end{document}